\documentclass{nature}

\usepackage{graphicx}
\makeatletter
\let\saved@includegraphics\includegraphics
\AtBeginDocument{\let\includegraphics\saved@includegraphics}
\renewenvironment*{figure}{\@float{figure}}{\end@float}
\makeatother

\usepackage[english]{babel}
\usepackage{bbold}
\usepackage{ulem}
\usepackage{bbm}
\usepackage{latexsym,amsmath,verbatim}
\usepackage{color}
\usepackage{rotating}
\usepackage{color}
\usepackage{caption}
\usepackage{amssymb,amsfonts,amsmath}

\usepackage{lineno}

\usepackage{xcolor}
\definecolor{RoyalBlue}{HTML}{4169e1}
\definecolor{ForestGreen}{HTML}{228b22}

\usepackage[hidelinks]{hyperref}

\usepackage{comment}
\usepackage{subcaption}

\usepackage{todonotes}
\usepackage{lineno}

\definecolor{mypink2}{RGB}{219, 48, 122}
\definecolor{zzgreen}{RGB}{46, 139, 87}

\title{Unraveling the growth mechanisms of complex networks with information thermodynamics}

\author{Zhang Zhang$^{1}$, Ran Xu$^{2}$, Weiwei Gu$^{3}$, Manlio De Domenico$^{5,\star}$, Jiang Zhang$^{3,4,\star}$, Yizhuang You$^{6,7,\star}$}

\begin{document}

\maketitle

\begin{affiliations}
\item Department of Physics, Centre for Nonlinear Studies, Hong Kong Baptist University, Hong Kong SAR, China.
\item Department of Systems Science, Faculty of Arts and Sciences, Beijing Normal University, Zhuhai 519087, China.
\item School of Systems Science, Beijing Normal University, No.19, Xinjiekouwai St, Haidian District, Beijing, 100875, China.
\item Swarma Research, Beijing, China.
\item Department of Physics and Astronomy "Galileo Galilei", University of Padua, Via F. Marzolo 8, 35131 Padova, Italy.
\item EdenCode Inc., San Jose, CA 95134, USA.
\item Department of Physics, University of California, San Diego, CA 92093, USA.
\end{affiliations}
\noindent$\star$ Corresponding authors:\\manlio.dedomenico@unipd.it\\ zhangjiang@bnu.edu.cn \\yzyou@physics.ucsd.edu
\vspace{-0.5truecm}
\noindent

\baselineskip24pt

\begin{abstract}
\vspace{5truecm}

Complex networks underpin natural and social systems, enabling the transport of energy, matter, and information. Yet generative models usually learn wiring patterns and let function emerge afterwards, limiting functional design and mechanism inference. Recent work shows network partition functions characterizing information thermodynamics can capture information flow and diffusion dynamics across scales. Here we make this descriptor generative. Guided by the diffusion-based partition function $Z(\tau)=\mathrm{Tr}(e^{-\tau L})$, a neural generator grows networks node by node, exposing attachment probabilities as interpretable growth rules. Comparisons with established network-generation theories show that the framework can infer data-consistent mechanisms and refine standard hypotheses, rather than merely reproduce target graphs. It also designs networks with prescribed dynamical properties and produces function-matched synthetic data that improves downstream graph learning tasks. This interpretable framework generates networks from prescribed dynamics, with potential uses in biological, social and technological systems where generative mechanisms remain hidden and task-relevant datasets are scarce.

\end{abstract}

\textbf{Introduction}

Complex networks describe the organization of systems ranging from neural circuits and metabolic pathways to power grids and social platforms~\cite{newman2003structure,bullmore2009complex,barabasi2004network,lazer2009computational}. Their connectivity shapes the transport of information, matter and energy, influencing collective properties such as synchronization and resilience~\cite{masuda2017random,Arenas2006,buldyrev2010catastrophic}. Common modeling approaches start from wiring rules and examine the collective behavior supported by the resulting structures~\cite{Watts1998}. However, to better understand the relationship between diverse network functions and their underlying structures, and in particular to design structures that support desired functions, we also need to consider the reverse direction. This means starting from functional requirements and seeking rules that generate suitable underlying network structures.

Research on network formation and functional design provides a basis for addressing this challenge. Classical models show how explicit local wiring rules shape global network structure, but the mechanisms they can explore are limited to prescribed rule families~\cite{barabasi1999emergence,krapivsky2000connectivity,papadopoulos2012popularity}. Deep learning expands this space, enabling models to learn more diverse formation processes and generate a wider range of network structures~\cite{you2018graphrnn,simonovsky2018graphvae,shi2020graphaf,vignac2023digress}. Despite this greater flexibility, both approaches remain largely guided by observed graph distributions or structural statistics, without explicitly constraining network dynamics. Function-oriented optimization incorporates requirements for transport, synchronizability or robustness into network construction objectives~\cite{Guimer2002,donetti2005entangled,schneider2011mitigation}. However, these objectives constrain selected aspects of performance without fully specifying multiscale dynamics. In real-world networks, complex functions often depend on multiscale dynamics, as exemplified by the maintenance of power-grid synchrony~\cite{tyloo2019key}, sensorimotor responses~\cite{bacik2016flow} and cortical decision-making~\cite{pinto2022multiple}. Learning flexible network formation rules under multiscale dynamical constraints to generate networks with desired functions therefore remains an important challenge.

To address this challenge, we introduce Z-GNN, which couples a multiscale description of network dynamics with a learnable growth process. In the absence of detailed dynamical priors, we adopt diffusion as a baseline model of network information flow, motivated by the maximum caliber principle~\cite{dixit2018perspective}. We use the diffusion partition function, $Z(\tau)=\mathrm{Tr}(e^{-\tau L})$, where $L$ is the graph Laplacian and $\tau$ is diffusion time, to describe the spectrum of relaxation rates across propagation scales~\cite{DeDomenico2016spectral,Ghavasieh2020SFT}. This provides a multiscale training target and a basis for functional objectives such as information efficiency~\cite{Ghavasieh2023NetForm}. A graph neural network assigns attachment probabilities from current node features and graph context as nodes are added sequentially. Training evaluates the completed network against the prescribed objective and adjusts these decisions through their accumulated global effects. What's more, rather than treating network generation as a black box, we explicitly model attachment probabilities, allowing us to analyze the learned rules and gain insight into the mechanisms of network formation.

We first test the framework's ability to rediscover known growth mechanisms in canonical network models. We then use real biological network data to derive an attachment rule that better matches  partition-function profiles and selected structural statistics than the standard popularity--similarity model~\cite{papadopoulos2012popularity}, demonstrating the framework's capacity to refine existing mechanistic descriptions. Turning to applications, we generate networks with high information efficiency through function-oriented design. We further extend the framework to graph deep learning, exploring a new paradigm in which target-network dynamics guide training data generation, with demonstrated potential to improve transfer to real networks. These results suggest a way to turn functional requirements into testable hypotheses about how networks form.

\section*{Results}

\textbf{Partition function-guided network generation}

Diffusion on a network evolves across multiple time scales, with its modes decaying at rates determined by the eigenvalues $\lambda_i$ of the graph Laplacian $L$~\cite{masuda2017random}. The partition function, $Z(\tau)=\mathrm{Tr}(e^{-\tau L})=\sum_i e^{-\tau\lambda_i}$, sums their contributions at diffusion time $\tau$. Intuitively, it sums the return probabilities at time $\tau$ across all starting nodes, reflecting how much information about the initial location diffusion retains~\cite{DeDomenico2016spectral}. At short diffusion times, spreading is predominantly local; as diffusion proceeds, it extends across the network and slower modes become dominant~\cite{villegas2023laplacian}. The complete $Z(\tau)$ curve encodes the Laplacian eigenvalue spectrum, providing a unified description of diffusion across multiple time scales.

The partition function also provides a common basis linking multiscale diffusion to a range of functional measures. For example, spectral entropy and free energy can be derived from $Z(\tau)$ and its derivatives~\cite{DeDomenico2016spectral,Ghavasieh2020SFT}. Spectral entropy characterizes the diversity of diffusion responses and has been used to reveal links between multiscale functional modules and information flow diversity in fungal networks~\cite{ghavasieh2021emergent}. Information efficiency, constructed within the same framework, captures the trade-off between promoting information propagation and preserving response diversity, providing a functional explanation for sparsity in real-world networks~\cite{Ghavasieh2023NetForm}. Building on the partition function's integrated description of multiscale dynamics and related functional properties, we use it to guide generative model training, linking network growth rules to function.

\begin{figure}[!htbp]
\centering
\includegraphics[width=1\linewidth]{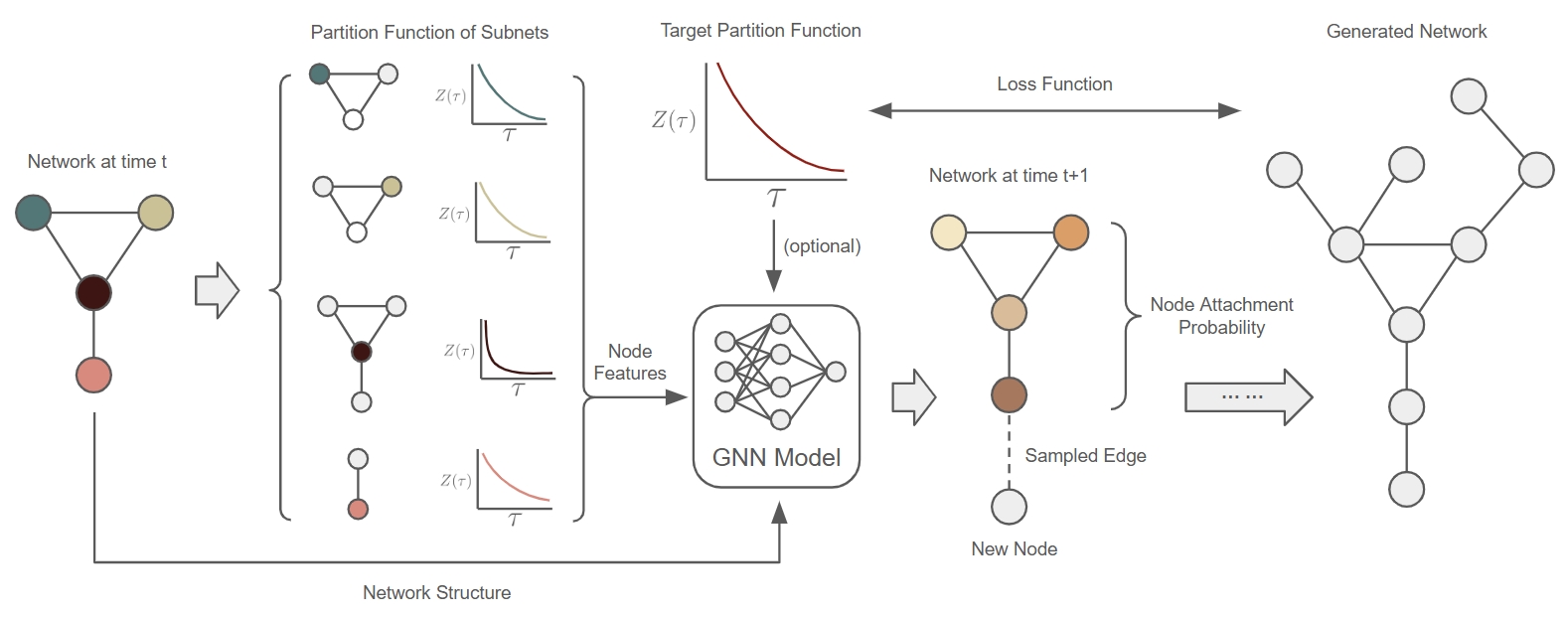}
\caption{\label{fig:architecture}\small{\textbf{Schematic diagram of the machine learning model workflow:} This diagram illustrates the process of new nodes continuously joining the existing network until it grows into the target network. At step $t$, the model has 4 nodes, and each node forms a local structure with its first-order neighbors. We use local partition-function features to represent these structures and to serve as node features. The desired partition function, node features, and the current network adjacency matrix are fed into the graph neural network model. The model outputs a normalized attention distribution, from which we sample new edges using the Gumbel-Softmax technique \cite{maddison2017concrete}. We repeat this process until the number of nodes reaches the target. The final network partition-function profile and the preset partition function are used to calculate the loss.}}
\end{figure}

Z-GNN represents network generation as a sequence of local attachment decisions (Fig.~\ref{fig:architecture}). Starting from a seed graph, the model adds one node at each step. A graph neural network~\cite{kipf2016semi} uses local connectivity and node features to assign attachment probabilities to existing nodes. The target partition function can additionally serve as a conditioning input, enabling a single model to generate networks with different multiscale dynamics. The number of connections made by each incoming node is controlled separately by the target density or experimental setting. The model samples connection targets from the learned probability distribution, adds the corresponding edges and updates the graph. This process continues until the network reaches the target size.

The target partition function provides global supervision for training. We minimize the discrepancy between the generated and target partition-function profiles across multiple diffusion times, constraining the cumulative outcome of local attachment decisions. To target specific aspects of network function, the training objective can instead be defined using a functional measure derived from the partition function. A Gumbel--Softmax relaxation provides a differentiable approximation to discrete edge sampling, allowing gradients from the final network objective to propagate through the growth process and update the attachment policy~\cite{jang2017categorical,maddison2017concrete}. Explicit attachment probabilities provide a basis for interpreting the growth process, allowing us to analyze the model's attachment decisions rather than use it solely as a black-box generator. By examining how attachment preferences depend on node attributes and network context, we can distill testable hypotheses about network growth.

\textbf{Rediscovery of Canonical Network Growth Mechanisms}

To validate that our function-guided approach can indeed learn the underlying generative principles of a network, we first tested its ability to rediscover the mechanisms of two canonical network models: the Barabási-Albert (BA) model and Watts-Strogatz (WS) model. We trained our model using only the target partition function derived from a single instance of a 100-node network for each class, without providing any explicit information about their growth rules.

\begin{figure}[!htbp]
\centering
\includegraphics[width=1\linewidth]{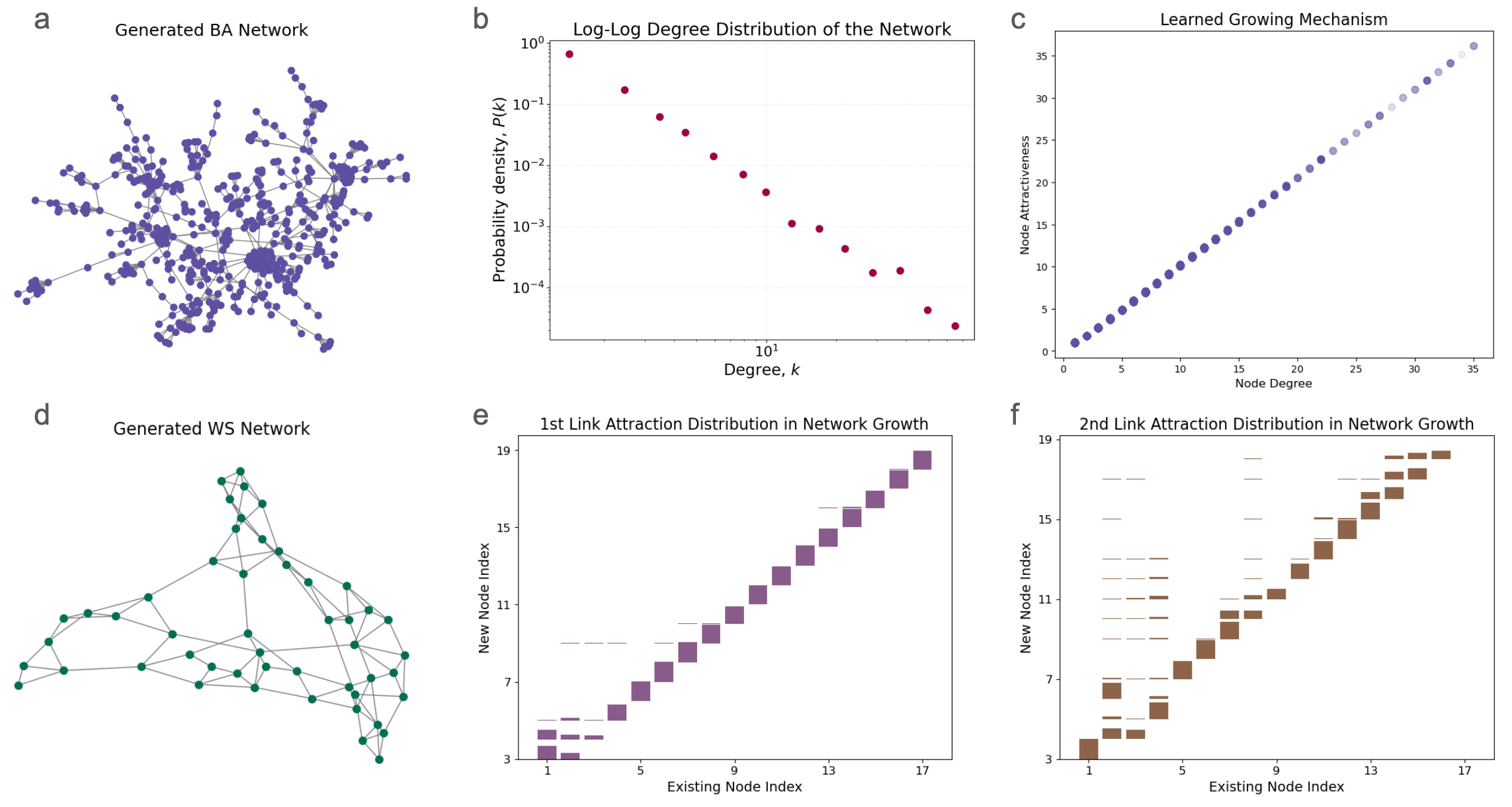}
\caption{\label{fig:synthetic_ba_ws}\small{\textbf{Generation of BA and WS Networks:} Subplot a: Visualization of the topology of a generated BA network; Subplot b: Degree distribution of the generated BA network. To show the statistical properties of degree distribution, we generated 30 networks and performed a statistical analysis. Subplot c: Relationship between node degree and node attractiveness. Subplot d: Generated WS small-world network; Subplot e: Probability distribution of the first edge connection when new nodes join, for generating subplot d. Subplot f: Probability distribution of the second edge connection when new nodes join.}}
\end{figure}

Our model successfully learned the mechanism of preferential attachment inherent to BA networks. When tasked with generating a network matching the BA target partition function, the resulting graph not only exhibited the characteristic scale-free topology with prominent hubs (Fig. \ref{fig:synthetic_ba_ws}a) but also a power-law degree distribution, a hallmark of BA networks (Fig. \ref{fig:synthetic_ba_ws}b). Most importantly, by inspecting the learned growth strategy, we found that the model had autonomously discovered the principle of preferential attachment (Fig. \ref{fig:synthetic_ba_ws}c). The learned "Node Attractiveness"—the probability of a new node connecting to an existing node—was found to be directly proportional to the degree of the existing nodes. This demonstrates that our model did not merely memorize a static structure but truly learned the underlying "rich-get-richer" dynamic. Consequently, having captured the generative rule itself, the model could extrapolate beyond the training data, successfully generating much larger BA networks (e.g., 500 nodes, Fig. \ref{fig:synthetic_ba_ws}a) that preserved the target dynamical profile.

Besides, our model also provides a novel, growth-based perspective on the formation of WS small-world networks. The original WS model is not a growth model but is constructed by rewiring a regular ring lattice. Our generative process, however, learned a sequential growth strategy that yields the same dynamical profile. The generated network correctly displays the small-world topology, characterized by high clustering and short average path lengths (Fig. \ref{fig:synthetic_ba_ws}d). An analysis of the learned attachment rule reveals a fascinating two-part mechanism. When adding a new node, the first edge is predominantly local, connecting to a recently added node with high probability, thereby establishing a ring-like lattice structure and ensuring high clustering (Fig. \ref{fig:synthetic_ba_ws}e). Subsequent edges, however, follow a different rule: while they still favor local connections, there is a non-trivial probability of forming long-range "shortcuts" to distant nodes (Fig. \ref{fig:synthetic_ba_ws}f). This learned two-pronged strategy—combining local chain-like growth with occasional long-range jumps—represents a novel generative mechanism for creating small-world networks from a growth-centric perspective, a mechanism discovered purely by optimizing for the network's global diffusion dynamics encoded by $Z(\tau)$.

Furthermore, the versatility of our framework extends to a broader class of generative processes. We demonstrate that the model can capture more generalized preferential attachment rules of growing networks, where node attractiveness scales with a tunable exponent of the degree ($k^\gamma$) \cite{krapivsky2000connectivity}. We also show its ability to generate networks along a continuous spectrum, smoothly interpolating between different levels of structural heterogeneity and local connectivity. These additional experiments are detailed in the Supplementary Information (Supplementary Notes 1 and 2).

\textbf{Mechanism Inference on Real Biological Networks}

The results above show that our framework can recover interpretable growth principles from the partition function in controlled synthetic networks. Building on this validation, we next examine whether the same framework can provide useful mechanistic insight for real networks where the underlying mechanism is not directly known and must be inferred from data. As a case study, we consider the \textit{E. coli} metabolic network (see Supplementary Note 3 for data processing details), and compare the mechanism inferred by our framework with a well-studied literature hypothesis, the popularity-similarity optimization (PSO) model \cite{papadopoulos2012popularity}.

\begin{figure}[!htbp]
\centering
\includegraphics[width=1\linewidth]{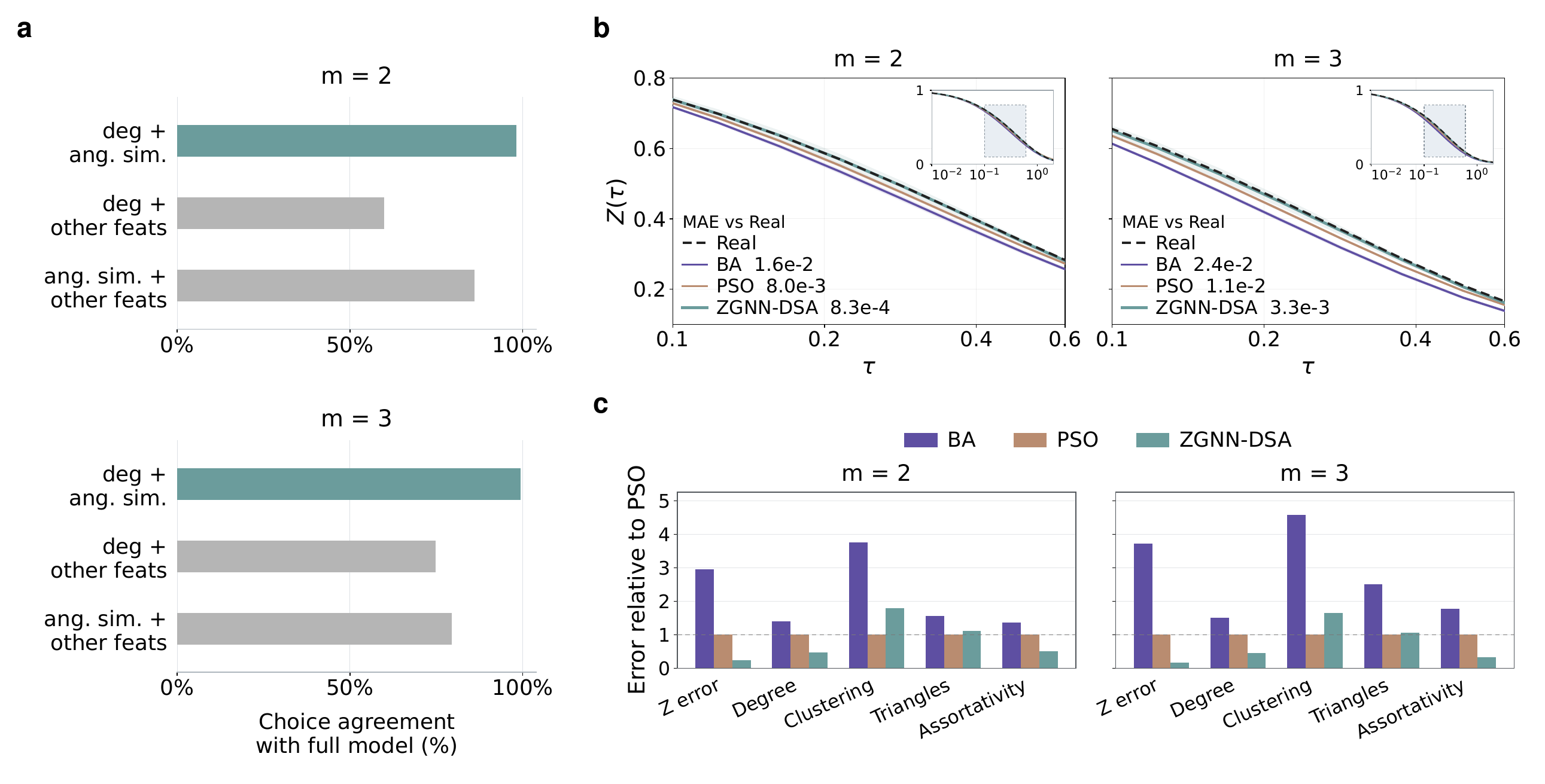}
\captionsetup{font={stretch=1.8}}
\caption{\label{fig:mprime}\small{\textbf{Inference and distillation of a popularity-similarity mechanism in a real metabolic network.} \textbf{a,} Feature-dependence analysis of the trained generator on \textit{E. coli} networks.    The vertical axis lists the retained input features: \textit{deg + ang.\ sim.} retains direct degree inputs and angular queries while masking other node and edge features; \textit{deg + other feats} retains degree and other features while masking angular queries; \textit{ang.\ sim. + other feats} retains angular queries and other features while masking direct degree inputs. The full model is the trained Z-GNN neural generator with all inputs retained. The horizontal axis shows choice agreement (\%): the percentage of comparisons in which the indicated input setting and the full model identify exactly the same highest-scoring attachment candidate. \textbf{b,}  Mean normalized partition-function curves, $\mathrm{Tr}(e^{-\tau L})/N$ (labelled $Z(\tau)$) for the real network and for networks generated by BA, PSO and  ZGNN-DSA for $m=2$ and $m=3$.  Shading denotes one standard deviation. Insets show the full range. MAE is the mean absolute difference between the mean generated and empirical curves over this range.  \textbf{c,}  Mean errors for BA, PSO and ZGNN-DSA in the partition function, degree distribution, mean clustering coefficient, triangle count and degree assortativity (horizontal axis). The vertical axis shows each method's mean error divided by the corresponding PSO mean error, so PSO is fixed at 1.}}
\end{figure}

We first asked which variables govern the decisions of the trained model. As shown in Fig. \ref{fig:mprime} subplot a,  masking either direct degree inputs or angular queries changes the highest-scoring candidate, whereas  retaining both while masking other features preserves almost all first-choice attachment decisions. This indicates that the  trained model relies strongly on the same two drivers emphasized by PSO. We then asked how these two drivers  could be combined in an explicit rule. To answer this, we performed a post hoc distillation  guided by the model's input dependence: we restricted the linking rule to depend only on node degree and angular similarity,  and selected its parameters by minimizing normalized partition-function mean-squared error on the  observed network data. This yielded a distilled degree--similarity attachment mechanism, termed ZGNN-DSA, with the following explicit linking law:

\begin{equation}
s_j = z((k_j + 1)^p) + \alpha z(\cos(\Delta \theta_j)),
\end{equation}

Here, $s_j$ denotes the attachment score assigned to candidate node $j$, $k_j$ is its current degree, and $\Delta\theta_j$ is its circular angular distance from the incoming node. The exponent $p$ controls the nonlinear popularity response, while $\alpha$ weights angular similarity relative to popularity. The operator $z(\cdot)$ denotes standardization over the current candidate set, placing the two contributions on a comparable scale. The distilled rule therefore balances a candidate’s relative popularity against its relative similarity to the incoming node. For comparison, the PSO mechanism can be written in the same degree-angle notation as a fixed popularity-similarity score, $s^{\mathrm{PSO}}_j \propto \log(k_j+1) - \log\left(\frac{\Delta \theta_j}{2}\right)$, with larger scores corresponding to more attractive attachment targets. Thus, both mechanisms depend on popularity and angular similarity, but PSO couples them through a fixed geometric form, whereas our distilled law separates the two effects  and fits the popularity response and similarity weight to the target partition-function profiles.

We then compare the distilled mechanism with PSO on the real \textit{E. coli} network. The  mean normalized partition-function curves generated by the distilled linking law are  closer to the  real-network reference than those generated by PSO in both settings (Fig. \ref{fig:mprime} subplot b). This improvement is not limited to the partition function.  The recovered mechanism also reduces degree-distribution and assortativity errors relative to PSO (Fig. \ref{fig:mprime} subplot c).

These results show that the framework can do more than extend mechanism inference from synthetic benchmarks to real biological networks. In this case, it also refines a well-studied literature hypothesis by recovering a mechanism that preserves the same two core drivers as PSO, but is not confined to its specific geometric coupling. The resulting linking law  includes an explicit power-law degree term in the attachment score and is directly testable because the roles of popularity and similarity can be examined separately.

\textbf{Generate Networks with Efficient Information Flow}

Having established that Z-GNN can recover interpretable growth rules from existing networks, we next asked whether the same framework could be used for function-driven network design. We focused on information efficiency, $\eta(\tau)$, which measures the gain in information flow relative to the loss of response diversity caused by network connectivity. This trade-off is especially meaningful at finite intermediate-to-large propagation scales, where perturbations have moved beyond local neighborhoods and the global topology begins to control long-range communication. In this regime, high $\eta(\tau)$ indicates that a network can support long-range information exchange without making responses to distinct perturbations indistinguishable. Previous work has shown that empirical biological and neural networks often retain higher $\eta(\tau)$ than matched random null models in this propagation regime, suggesting that this propagation--diversity balance is a functional organizing principle for networks whose performance depends on coordinating distant components while preserving specialized local responses. We therefore used $\eta(\tau)$ as a design objective, asking whether Z-GNN could generate networks that realize this high-efficiency property under a fixed connection budget. This generative capability could benefit downstream tasks in systems that face the same trade-off, including distributed sensing, communication, multi-agent control, and brain-inspired architectures.

\begin{figure}[!htbp]
\centering
\includegraphics[width=1\linewidth]{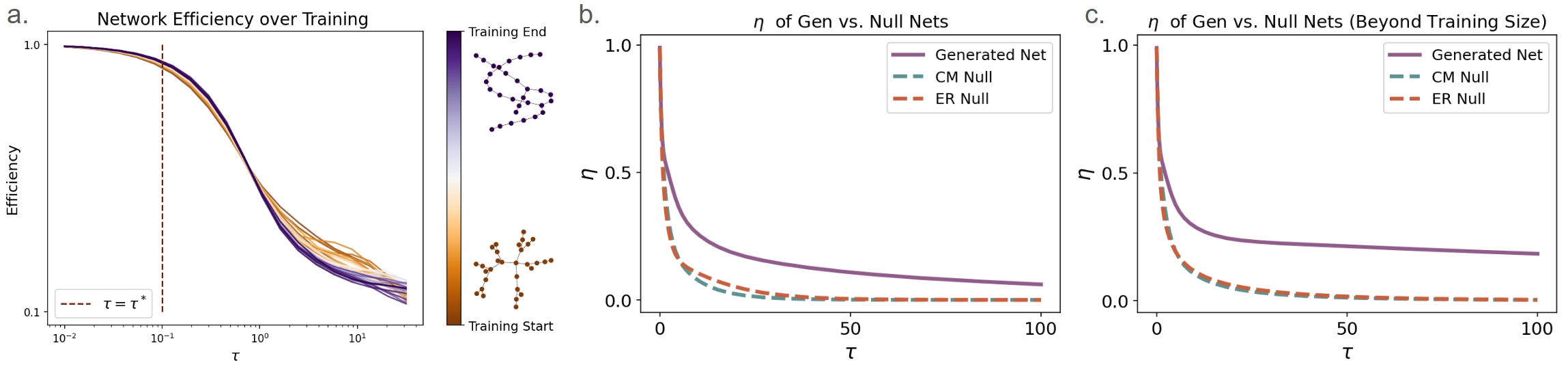}
\caption{\label{fig:efficiency}\small{\textbf{Generate High-Efficiency Network:} Subfigure a: The process of optimizing networks to achieve high efficiency at a specific $\tau^{\star}$. Subfigure b: Comparison between the efficiency curves of networks generated to maintain high efficiency when $\tau$ is large and those of the null model. Subfigure c: Building on subfigure b, the model continues to operate and generates a larger network (1,000 nodes), which still exhibits high efficiency when $\tau$ is large.}}
\end{figure}

To achieve this goal, we modified our training objective to reward the generation of networks whose efficiency $\eta(\tau)$ remained high, particularly at a target diffusion time $\tau^{\star}$. Fig. \ref{fig:efficiency}a visualizes this optimization process (with $\tau^{\star} = 0.1$). Initially, the model generates simple, star-like structures with rapidly decaying efficiency curves (orange lines). As training progresses, the model learns to generate more intricate topologies whose efficiency progressively increases at the target diffusion time $\tau^{\star}$ (purple curves), thereby achieving the prescribed high-efficiency objective. The final generated network (Fig. \ref{fig:efficiency}a, inset "Training End") exhibits a much slower decay in efficiency compared to the initial structure.

Crucially, the high-efficiency networks produced by our model possess non-trivial structural organization. We compared a generated network with two standard null models: an Erdős-Rényi (ER) network with the same number of nodes and edges, and a Configuration Model (CM) network with the same degree sequence \cite{molloy1995critical}. As shown in Fig. \ref{fig:efficiency}b, the generated network maintains significantly higher efficiency at large $\tau$. This demonstrates that our model did not merely arrive at a specific degree distribution, but discovered a wiring pattern optimized for efficient long-range information flow.

Finally, we confirmed that the model had learned a scalable generative principle rather than a fixed-size template. By applying the learned growth rule to generate a network larger (1,000 nodes) than those seen during training (50 nodes), we found that the resulting larger network also exhibited a superior efficiency profile compared to its corresponding null models (Fig. \ref{fig:efficiency}c). This capacity for extrapolation is a critical feature, enabling the design of large-scale, functionally optimized networks based on principles learned from smaller systems.

\textbf{Dynamics-Matched Synthetic Training Data for Graph Learning}

\begin{figure}[!htbp]
\centering
\includegraphics[width=1\linewidth]{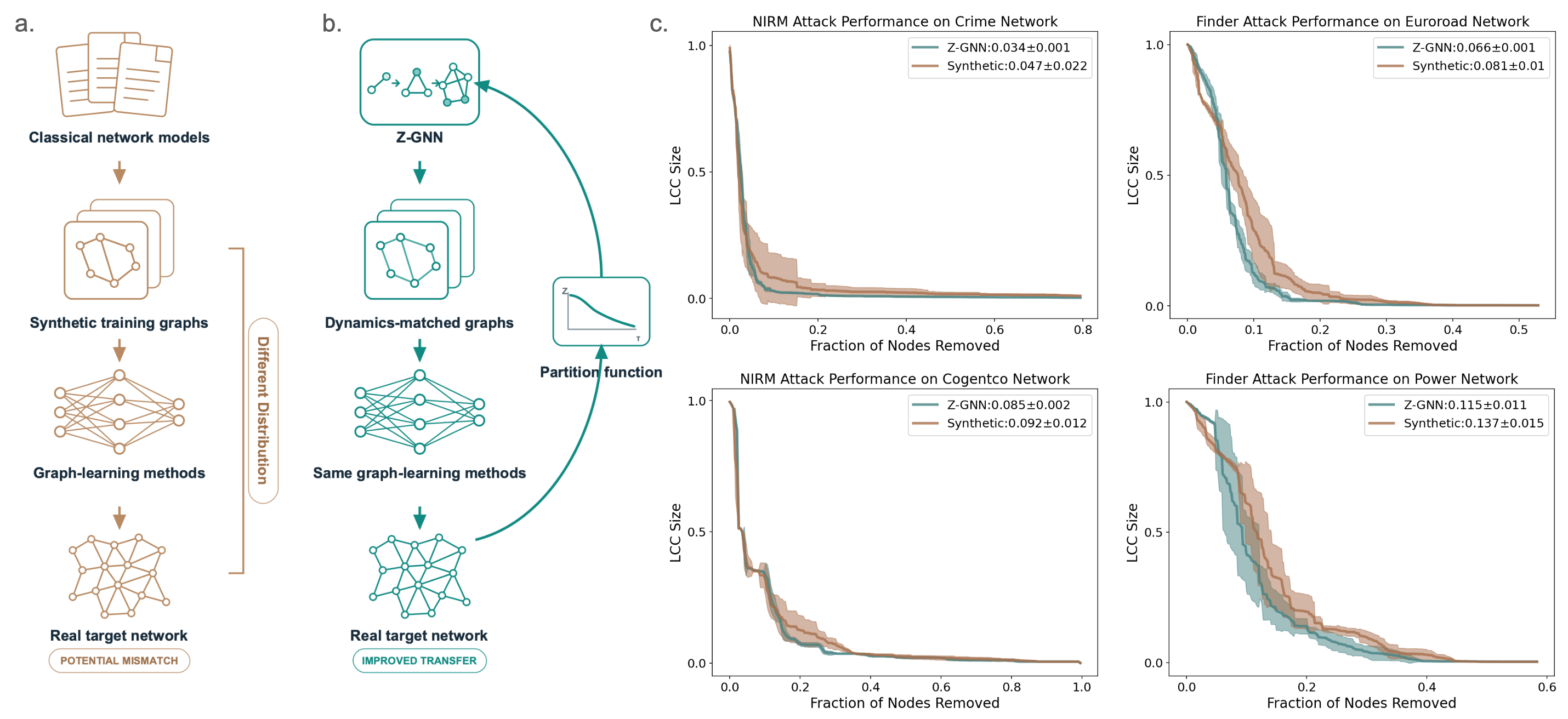}
\caption{\label{fig:attack}\small{\textbf{Dynamics-matched synthetic training data improve graph-learning transfer.} a, Conventional training on graphs generated by classical network models may cause a distribution mismatch with the target network. b, Z-GNN generates dynamics-matched training graphs conditioned on the target network’s partition-function profile. c, Network-dismantling performance of NIRM on Crime and Cogentco, and FINDER on Euroroad and Power. Models trained on Z-GNN-generated graphs achieve lower LCC curves and AUC values than those trained on conventional synthetic graphs. Shaded regions indicate variability across runs; lower values indicate better performance.}}
\end{figure}

In many graph-learning problems, a common practical strategy is to train models on small synthetic networks and subsequently deploy them on much larger real-world networks \cite{dai2017learning}. This strategy, illustrated in Fig. \ref{fig:attack} subplot a, is often necessary because empirical networks from the same domain are limited in number, while obtaining task-specific labels can be prohibitively expensive for large networks. Network dismantling provides a representative example: identifying optimal node-removal sequences involves a combinatorial search, making reliable ground-truth supervision feasible only for very small networks. Small synthetic networks therefore provide not merely convenient training data, but tractable instances on which sufficient task supervision can be constructed.

Reliable generalization in machine learning generally requires the training and test data to follow similar distributions. However, training networks generated by generic models such as ER, BA, and WS may differ substantially from the target network in both structure and dynamics, making transfer performance uncertain. Increasing the number and diversity of generic synthetic samples may broaden the training distribution, but this is inefficient and may still fail to cover the distribution of the target network.

Z-GNN addresses this problem by generating training data conditioned on the target network itself (Fig. \ref{fig:attack} subplot b). Given an unlabeled real network, we extract its normalized partition-function profile and generate a collection of smaller networks with similar profiles. Task-specific labels can then be computed efficiently on these small networks and used to train a downstream graph-learning algorithm, which is subsequently applied to the target network without requiring its task labels. Networks with similar normalized partition-function profiles have aligned Laplacian relaxation modes and consequently exhibit similar global diffusion-return behavior and associated information-thermodynamic properties, including internal energy and size-adjusted entropy and free energy, over the considered propagation scales \cite{zhang2025coarse}.

To evaluate this general strategy in a concrete setting, we selected network dismantling as a representative downstream task. We chose NIRM and FINDER, two established state-of-the-art learning-based methods that represent complementary learning paradigms. NIRM uses a graph attention network trained through supervised learning on optimal dismantling solutions obtained by exhaustively solving tiny graphs, whereas FINDER formulates network dismantling as a sequential decision problem and learns a node-removal policy through deep reinforcement learning \cite{zhang2022dismantling,fan2020finding}. We evaluated the methods on the Crime co-offending network, Cogentco telecommunications backbone, Euroroad transportation network and the Power infrastructure network \cite{decker1991stlouis,subelj2011robust,Watts1998,knight2011topology}. Further experimental details are provided in Supplementary Note 5. As shown in Fig. \ref{fig:attack} subplot c, across all four target networks, models trained on target-specific graphs generated by Z-GNN consistently outperformed the same methods trained on conventional synthetic graphs. These results demonstrate that dynamics-matched synthetic training graphs improve transfer to the corresponding real networks and support target-conditioned data generation as a general strategy for graph-learning tasks.

\section*{Discussion}

Research in network science and related fields is expanding from analyzing the functions supported by network structures to understanding how functional demands shape network organization. Task-driven neural models illustrate how computational requirements and resource constraints can give rise to characteristic patterns of connectivity~\cite{kanwisher2023using,bernaez2023incorporate}. Our framework provides a trainable and interpretable approach to investigating this relationship, connecting multiscale dynamical requirements with local attachment decisions.

We first evaluated the framework's ability to recover known mechanisms and refine existing descriptions in classical models and biological networks. It recovered preferential attachment in BA networks and identified an alternative growth process producing WS-like networks. For the \textit{E. coli} metabolic network, the distilled attachment rule retained popularity and similarity while modifying their functional forms and combination, improving  agreement with the observed partition-function profiles, degree distributions and assortativity. This progression illustrates how machine learning can contribute to mechanistic theory: flexible models explore candidate relationships, which can then be distilled into concise expressions for comparison with established explanations.

Building on these mechanistic investigations, the information-efficiency experiment demonstrates the feasibility of guiding network generation with an explicit functional objective. Related design needs arise in transport networks that balance efficiency, reliability and cost~\cite{tero2010rules}, programmable materials with prescribed responses~\cite{rocks2019limits}, and artificial neural networks that support multiple tasks~\cite{wu2026task}. Combined with appropriate dynamical models and implementation constraints, a learnable generative process could provide candidate structures for such problems. Varying functional requirements and resource budgets could further reveal which combinations of performance are attainable and where trade-offs arise.

We further applied function-guided generation to graph learning, using the target network's multiscale dynamics to construct small synthetic training graphs that improved dismantling performance on the real networks examined. These results support using the dynamics of the target system to guide training data design, connecting our approach with broader efforts to construct training data and learning experiences~\cite{wang2023selfinstruct,hafner2025mastering}. The framework provides a physically grounded basis for designing synthetic data and studying which system properties support transfer. Incorporating downstream learning feedback could allow dynamics and task requirements to jointly guide data generation, making training data construction part of the learning process.

The main limitation of the current framework is end-to-end training at large network sizes. Although policies learned on small networks can generate larger ones, including the 1,000-node networks demonstrated here, training has been validated primarily at small scales. The loss on the final network must be backpropagated through the full growth trajectory, increasing computational and memory requirements as the trajectory lengthens. Observed or inferred intermediate states could support staged training or auxiliary supervision, reducing reliance on feedback from the final network. Methods that use machine learning to reconstruct network evolution histories offer a possible source of candidate intermediate states when historical observations are limited~\cite{wang2024reconstructing}. Graph diffusion models with parallel or sparse updates offer another direction for improving scalability~\cite{chen2023efficient}. Their denoising steps, however, generally lack a direct correspondence to node attachment decisions, requiring additional approaches to interpreting the formation process.

Overall, linking functional requirements to network formation makes generation a means of investigating structure--function relationships. By learning how to construct networks that support particular functions, we also explore how complex systems can acquire those functions, allowing understanding and design to inform one another.

\begin{small}
\section*{Methodology}

\subsection{Training Target and Node-Level Inputs}

Given a target network with adjacency matrix $A$, we construct its combinatorial graph Laplacian $L=D-A$, where $D$ is the diagonal degree matrix. The target partition-function profile is then evaluated as $Z(\tau_k)=\mathrm{Tr}[\exp(-\tau_k L)]$ on a fixed set of diffusion scales $\{\tau_k\}$. These scales are uniformly sampled in logarithmic space, so that the target covers both short-time local diffusion and long-time global propagation without overconcentrating samples at large $\tau$. The resulting multi-scale partition-function profile is precomputed for each target network and used as the training target.

For each generated graph, the same partition-function profile is computed after the autoregressive growth process reaches the target size. The training loss measures the discrepancy between the generated and target profiles over the sampled diffusion scales, using a mean absolute error. This provides a global constraint on the generated network: the loss is not assigned to individual attachment decisions, but to the final graph produced by the full sequence of growth steps. In this way, local attachment rules are optimized indirectly through their accumulated effect on the network-level partition-function profile.

At each growth step, node-level inputs are constructed from the current partially generated graph. For each existing node, we extract the local subgraph induced by the node and its first-order neighbors, compute the Laplacian of this local subgraph, and evaluate its local partition-function features. These local features provide each candidate attachment node with a representation of its immediate structural and diffusion environment. After a new node and its incident edges are added, the affected local features are updated and used as inputs for the next growth step.

\subsection{Autoregressive Growth Model}

The generator constructs a network through an autoregressive growth process. Starting from a small seed graph, the model adds one new node at each step until the generated network reaches the target number of nodes. At growth step $t$, the current partial graph $G_t$, together with its node-level features, is passed to a graph neural network. The model then evaluates all existing nodes in $G_t$ as candidate attachment targets for the incoming node.

The graph neural network defines the attachment rule used during growth. Through message passing on the current graph, each existing node receives an updated hidden representation that summarizes its local context within $G_t$. A readout layer maps this representation to a scalar attachment score. The scores over all existing nodes are normalized into an attachment probability distribution, which represents how likely the incoming node is to connect to each existing node. Because this distribution is explicitly computed at every growth step, it can be inspected directly as the learned growth rule of the generator.

The number of edges added with each incoming node is controlled separately from the attachment probabilities. In target-matching experiments, this edge budget is chosen to match the average degree or edge density of the target network. In experiments with a fixed generative setting, the number of new edges can instead be set directly. Once the number of edges is determined, the GNN attachment distribution determines the attachment targets.

Since edge formation is a discrete operation, training uses a hard Gumbel-Softmax relaxation to sample attachment decisions while preserving a differentiable path for optimization. The sampled edges are inserted into the adjacency matrix, and the node features and graph connectivity representation are updated before the next growth step. After the graph reaches the target size, the partition-function loss is computed on the final graph and gradients are backpropagated through the sequence of relaxed attachment decisions.

\subsection{Task-Dependent Framework Adaptations}

The framework can be adapted to different generation tasks by changing how the partition-function profile enters the model. When the goal is to recover a fixed generative mechanism or to fit a single target network, the partition-function profile is mainly used as the final training target: the model grows a graph from the current node-level features, and the generated graph is supervised through the partition-function loss after growth is complete. In this setting, the model input only needs to describe the current partial graph and any simple control variables, such as network size or edge budget. By contrast, when a single generator is required to adapt to multiple target profiles, the target partition-function profile can also be used as an input signal. We encode the target profile into a low-dimensional prompt and concatenate this prompt to the node features at each growth step. In this target-conditioned setting, the partition function therefore plays two roles: it guides local attachment decisions during growth and also defines the final loss used to train the generated graph. Further details are provided in Supplementary Note 2.

The same framework also allows the training target and node inputs to be modified when the task provides additional information. The objective does not have to be restricted to partition-function matching; any differentiable quantity computed from the generated graph, its Laplacian, or an associated dynamical descriptor can be used as the loss. For example, in the high-efficiency network design experiment, the objective is changed from matching a target partition-function profile to maximizing information efficiency, implemented by minimizing $-\eta(\tau^{\star})$ at a specific $\tau^{\star}$. Similarly, the node-level inputs can be adjusted when prior knowledge identifies a specific feature as central to the growth process. For instance, in settings where degree is known to drive attachment, as in the BA model, degree can be supplied directly as a node feature. This flexibility allows the same autoregressive generator to be used both for mechanism inference and for function-driven network design.

\subsection{Biological-network mechanism analysis}

For each $m=2,3$, we used eight \textit{E. coli} snapshots (30--100 nodes in increments of ten). Input dependence was evaluated on four full-model trajectories per snapshot. At each step, the same trained network was scored with complete or masked inputs, retaining graph structure and target conditioning. Direct degree inputs or angular queries $[\cos\Delta\theta,\sin\Delta\theta,|\Delta\theta|/\pi]$ were zeroed individually; retaining both involved zeroing other node and edge features. Angles were latent generator coordinates. Highest-score agreement was pooled over growth steps (1984 and 1952, respectively); the full model advanced every trajectory.

ZGNN-DSA grew from a complete graph of $m+1$ nodes, with node angles sampled uniformly from $[0,2\pi)$ and fixed thereafter. Each incoming node selected $m$ distinct targets without replacement using weights $\exp(s_j/T)$, where $T$ is the sampling temperature. Score components were standardized across candidates using population standard deviations; components with standard deviation below $10^{-12}$ were zeroed. Parameters $(p,\alpha,T)$ were $(1,4,0.5)$ and $(0.4,2,0.5)$ for $m=2$ and $m=3$, respectively. The rule was calibrated by grid search minimizing mean normalized partition-function MSE over the same eight snapshots, using two realizations per snapshot. Evaluation fixed these parameters and used 32 realizations per snapshot; PSO used $\gamma=2.1$ and temperature $0.1$. This evaluates repeated generation on the fitted snapshots. Formula generation requires no neural-network scoring or target-profile encoding.

Figure~\ref{fig:mprime}b,c uses identical generated graphs and normalized profiles $\widetilde Z(\tau)=\mathrm{Tr}(e^{-\tau L})/N$. Panel b reports mean curves and their MAE against the mean empirical curve over 20 logarithmically spaced scales from $0.01$ to $2$. Shading denotes population standard deviations across 256 generated graphs. Panel c first computes each generated graph's errors against its target, then divides the mean errors by PSO's corresponding means. Its spectral error is MSE over ten logarithmically spaced scales from $10^{-3}$ to $10^{1.8}$. Structural errors comprise degree-distribution Kolmogorov--Smirnov distance, absolute mean-clustering and assortativity differences, and relative triangle-count error $|n_{\triangle}(H)-n_{\triangle}(G)|/\max(n_{\triangle}(G),1)$, where $H$ and $G$ denote generated and target graphs. Non-finite assortativity coefficients were set to zero.

\end{small}

\section*{Acknowledgments}
This work was supported by grants from National Natural Science Foundation of China (Grant No.62503038,42450183),the Fundamental Research Funds for the Central Universities and the National Key Research and Development Program of China (2024YFB3108400); \\We thank the Swarma Club reading group for inspiring discussions.

\noindent\textbf{Author contributions:} Z.Z., W.W.G., M.D.D., J.Z., and Y.Z.Y. conceived the study and designed the research. Z.Z. and R.X. performed the computational experiments and analyzed the results. Z.Z. developed the software and prepared the figures. Z.Z., M.D.D., J.Z., and Y.Z.Y. wrote and revised the manuscript. M.D.D., J.Z., and Y.Z.Y. supervised the research.

\noindent\textbf{Competing interests:} The authors declare that they have no competing interests.

\section*{Code and Data Availability}
All data and code used in this study can be accessed at our GitHub repository:\\ \url{https://github.com/3riccc/z_gnn_network_generation}

\clearpage  % This ensures that all figures and tables are placed before the references

\begin{small}
\nocite{Ghavasieh2023generalized,erdos1959random,holme2002growing,braunstein2016network}

\end{small}

\end{document}

\maketitle
\vspace{-2.5em}
\begin{center}
\begin{minipage}{0.95\textwidth}
\centering

Zhang Zhang$^{1}$, Ran Xu$^{2}$, Weiwei Gu$^{3}$, Manlio De Domenico$^{5,\star}$, Jiang Zhang$^{3,4,\star}$, Yizhuang You$^{6,7,\star}$

\vspace{0.75em}
\footnotesize
$^{1}$Department of Physics, Centre for Nonlinear Studies, Hong Kong Baptist University, Hong Kong SAR, China.

$^{2}$Department of Systems Science, Faculty of Arts and Sciences, Beijing Normal University, Zhuhai 519087, China.

$^{3}$School of Systems Science, Beijing Normal University, No.19, Xinjiekouwai St, Haidian District, Beijing, 100875, China.

$^{4}$Swarma Research, Beijing, China.

$^{5}$Department of Physics and Astronomy "Galileo Galilei", University of Padua, Via F. Marzolo 8, 35131 Padova, Italy.

$^{6}$EdenCode Inc., San Jose, CA 95134, USA.

$^{7}$Department of Physics, University of California, San Diego, CA 92093, USA.

\vspace{0.75em}
$^\star$ Corresponding authors: manlio.dedomenico@unipd.it; zhangjiang@bnu.edu.cn; yzyou@physics.ucsd.edu
\end{minipage}
\end{center}
\vspace{1em}

\noindent
This Supplementary Information is organized as a standalone file accompanying the main manuscript. It provides methodological details, data processing information, additional validation experiments, and extended results that support the main text. Supplementary figures, tables and equations are numbered independently from the main manuscript. References use the unified numbering of the reference list in the main manuscript.

\setcounter{tocdepth}{1}
\tableofcontents
\clearpage

\section{Supplementary Note 1: Continuous Generation across Structural Spectra}

Having shown that the partition-function-guided model can recover the mechanisms of canonical network classes, we next asked whether it can represent and generate networks along continuous structural spectra. This question is important because empirical networks rarely correspond exactly to discrete idealized models; instead, networks with comparable size and density may exhibit continuously varying degree heterogeneity and local clustering. We therefore examined whether the multiscale partition function \(Z(\tau)\) systematically encodes such structural variation and, more importantly, whether a generator conditioned only on \(Z(\tau)\) can translate continuous changes in global dynamical response into corresponding changes in network organization. This experiment extends mechanism recovery from isolated structural endpoints to conditional generation across heterogeneous network ensembles.

We constructed two families of networks with 50 nodes and an average degree of approximately four, varying continuously in degree heterogeneity and local clustering, respectively. To vary degree heterogeneity, we initialized a regular ring network and progressively rewired its edges using a degree-weighted attachment rule while preserving the number of nodes, number of edges, and network connectivity. Degree heterogeneity was quantified by the Gini coefficient of the degree sequence, and networks representing 45 progressively increasing heterogeneity levels were selected from the rewiring trajectory. To vary local clustering, we generated Watts–Strogatz networks with continuously increasing rewiring probability [\href{Manuscript.pdf\#cite.Watts1998}{8}], producing a trajectory from highly clustered lattice-like networks to increasingly randomized networks with low average clustering. For every network, we calculated the normalized partition-function profile over multiple diffusion scales and encoded this profile as a continuous prompt for the corresponding generative model. Neither the degree Gini coefficient, the average clustering coefficient, nor the rewiring probability was supplied as a training target. We evaluated the generated networks at two levels: reproduction of the target \(Z(\tau)\) profile and recovery of the structural statistic associated with each trajectory.

\begin{figure}[!htbp]
\centering
\includegraphics[width=1\linewidth]{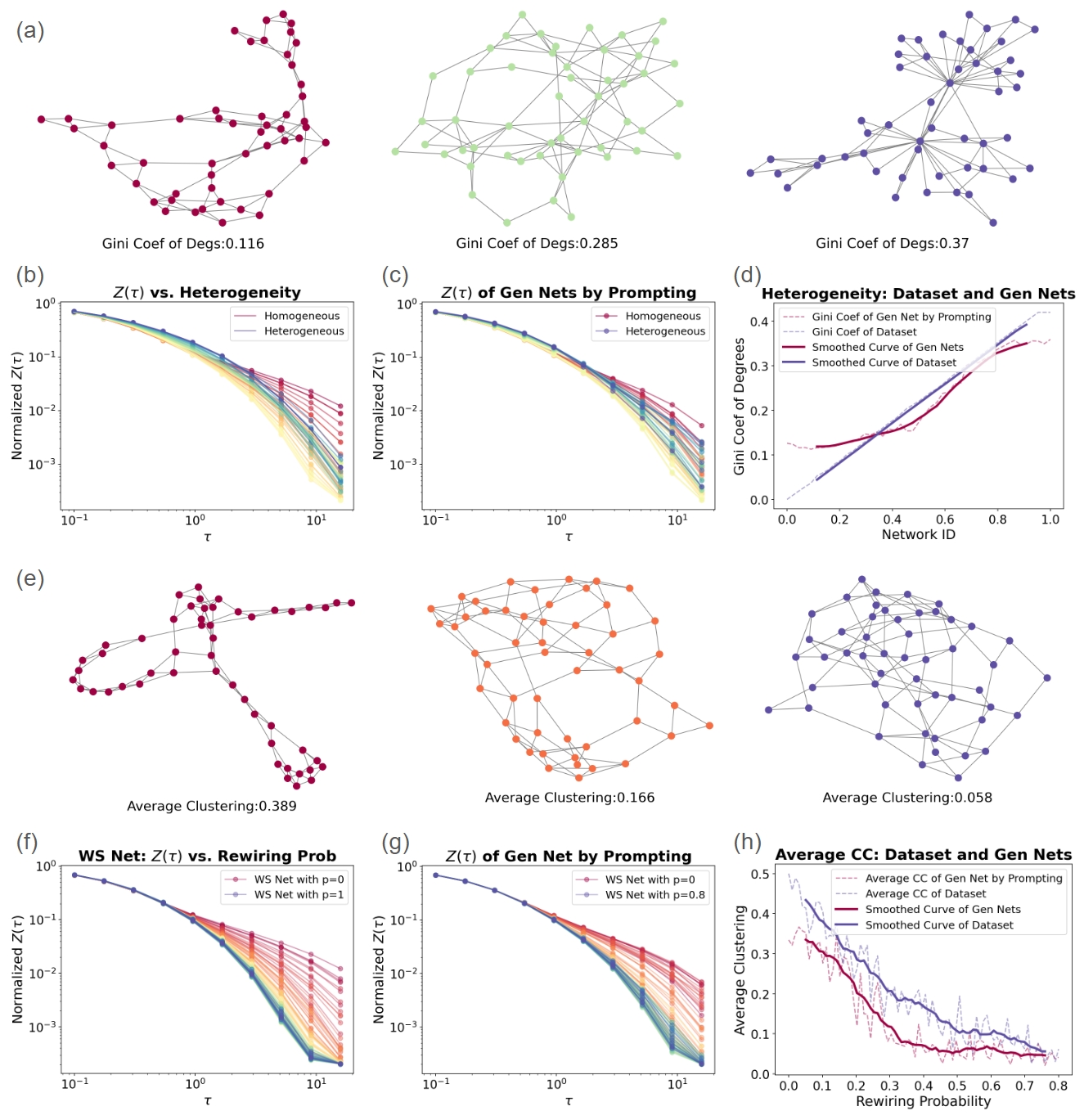}
\caption{\label{fig:hete}\small{\textbf{Partition-function prompting recovers continuous variation in degree heterogeneity and local clustering.} Subplot a, Representative generated networks along the degree-heterogeneity sequence; labels give the Gini coefficient of the degree distribution. Subplot b,c, Normalized partition functions \(Z(\tau)\) of the target networks (b) and the corresponding generated networks (c) across diffusion scale \(\tau\). Subplot d, Degree Gini coefficients of the target (blue) and generated (magenta) networks along the ordered heterogeneity sequence. Dashed lines show individual values and solid lines show ten-network moving averages. Subplot e, Representative generated networks along the Watts–Strogatz rewiring sequence; labels give the average clustering coefficient. Subplot f,g, Normalized partition functions of the target Watts–Strogatz networks (f) and the corresponding generated networks (g) over increasing rewiring probability. Subplot h, Average clustering coefficients of the target (blue) and generated (magenta) networks as a function of rewiring probability. Dashed lines show individual values and solid lines show ten-network moving averages. Colours in a–c and e–g indicate position along the corresponding structural sequence.}}
\end{figure}

Figure \ref{fig:hete} shows that the partition-function-guided generator can recover continuous variations in network structure. For degree heterogeneity, the generated networks exhibit visibly different levels of connectivity concentration, ranging from relatively homogeneous structures to hub-dominated topologies (Fig. \ref{fig:hete}a). Their partition-function profiles closely reproduce those of the target networks (Fig. \ref{fig:hete}b-c), while their degree Gini coefficients follow the target trend across most of the examined range (Fig. \ref{fig:hete}d), indicating that the structural heterogeneity encoded in \(Z(\tau)\) can be largely recovered during generation. Similar results are obtained for local clustering: the model reproduces the target partition-function profiles and generates networks whose average clustering varies consistently with that of the WS ensemble (Fig. \ref{fig:hete}e–h). Together, these results demonstrate that conditioning on \(Z(\tau)\) enables continuous control over both degree heterogeneity and local clustering.

Together, these experiments show that partition-function-guided generation is not limited to reproducing fixed network classes. By varying the target \(Z(\tau)\), the model generates networks with gradual changes in degree heterogeneity or local clustering, even though these structural statistics are not directly provided during training. This demonstrates that our framework can extract the rich multiscale information encoded in \(Z(\tau)\) and use it to guide network structure generation. This further suggests that the framework can move beyond recovering individual network classes and support generation across continuous structural variations.

\section{Supplementary Note 2: Learning continuously varying attachment rules in random growing networks}

The recovery of preferential attachment in Barabási–Albert networks [\href{Manuscript.pdf\#cite.barabasi1999emergence}{9}] demonstrates that our framework can identify a single canonical growth rule. We next asked whether it could distinguish a continuous family of related mechanisms and adapt its local attachment strategy accordingly. To this end, we extended the analysis to random growing networks (RGNs) with varying attachment strengths [\href{Manuscript.pdf\#cite.krapivsky2000connectivity}{10}].

In an RGN, nodes are added sequentially, and each new node connects to an existing node \(i\) with probability \(P(i)\propto k_i^\gamma\), where \(k_i\) is the current degree and \(\gamma\) controls the strength of preferential attachment. We generated target networks with \(\gamma\) continuously ranging from 0.2 to 2.0. For each target, its partition-function profile was used both as conditioning information and as the optimization target, enabling a single model to learn different growth strategies for different spectral responses.

\begin{figure}[!htbp]
\centering
\includegraphics[width=1\linewidth]{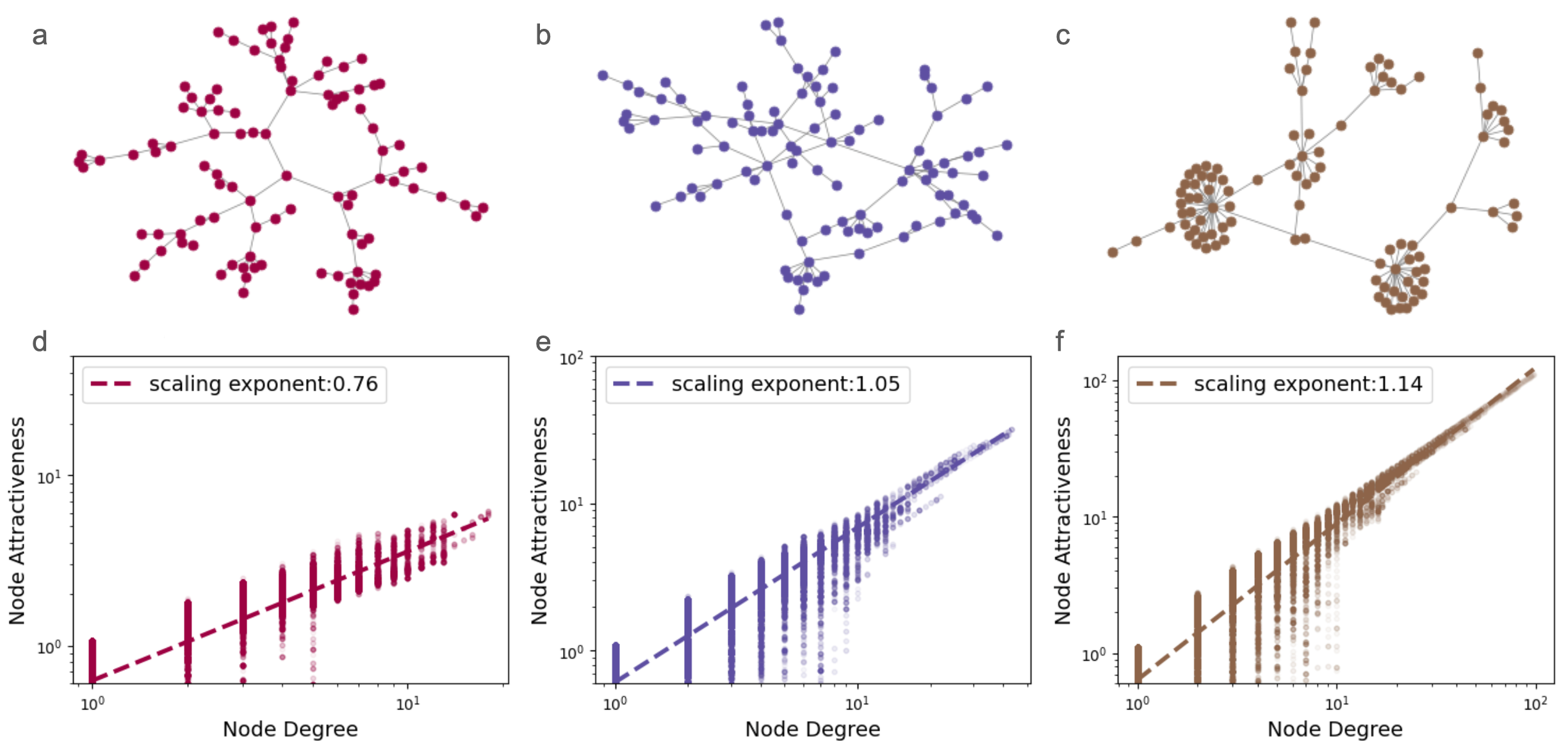}
\caption{\label{fig:rgn}\small{\textbf{Partition-function conditioning controls attachment rules in random growing networks:} Subplot a-c: Representative networks generated under three partition-function conditions. Subplot d–f, Node attractiveness versus degree during network growth. Dashed lines show power-law fits, \(a(k)\propto k^{\hat{\gamma}}\), with exponents of 0.76, 1.05 and 1.14, respectively. The increasing exponents demonstrate condition-dependent modulation of preferential attachment.}}
\end{figure}

After training, we selected three partition-function conditions and generated multiple networks under each condition. During growth, we recorded the degree of every existing node and its attractiveness predicted by the model. The resulting relationships were well described by \(a(k)\propto k^{\hat{\gamma}}\), with fitted exponents of 0.76, 1.05, and 1.14, respectively (Supplementary Fig. \ref{fig:rgn}d–f). Thus, changing only the partition-function condition produced a systematic increase in the effective strength of preferential attachment.

These results show that the partition function acts not only as a constraint on global network properties but also as a control signal for local attachment decisions. A unified generator can therefore switch between distinct growth regimes and translate macroscopic spectral responses into interpretable microscopic rules. This extends the framework from recovering a single canonical mechanism to learning controllable variation across a continuous family of network growth processes.

\section{Supplementary Note 3: Construction and Pseudo-temporal Preprocessing of the E. coli Metabolic Network}

We used the iAF1260 genome-scale metabolic model from the BiGG Models database, corresponding to Escherichia coli K-12 MG1655 and containing 1,668 metabolites and 2,382 reactions. Metabolites were represented as nodes, and an undirected edge was placed between two metabolites if they participated in at least one common reaction. The number of shared reactions was initially recorded as the edge weight. Reaction directionality and stoichiometric coefficients were not retained in the projection. To prevent nonspecific co-occurrences of water, protons, and energy or redox carriers from artificially connecting otherwise distinct metabolic pathways, we removed currency metabolites with the compartment-independent identifiers h, h2o, atp, pi, adp, ppi, nad, nadh, amp, nadp, and nadph, and retained only the largest connected component. The original metabolite projection contained 1,668 nodes and 11,056 edges. After preprocessing, the resulting connected network contained 1,625 nodes and 5,970 edges, with an average degree of 7.3477 and an average clustering coefficient of 0.3103.

Because iAF1260 is a static metabolic reconstruction and does not provide metabolite appearance times or node-level evolutionary timestamps, we constructed a relative pseudo-time based on the hypothesis from previous studies of metabolic evolution that highly connected metabolites are more likely to belong to an ancient and conserved metabolic core. Specifically, node degrees were calculated in the complete preprocessed network, and nodes were ordered in decreasing degree so that highly connected metabolites appeared earlier in the pseudo-growth process. Ties in degree were resolved by metabolite identifier to ensure deterministic and reproducible ordering. To balance the analysis of the highly connected core with the computational cost of full-graph training, we constructed eight nested node prefixes containing the first 30, 40, 50, 60, 70, 80, 90, and 100 nodes in this fixed ordering. These networks should be interpreted as degree-ranked pseudo-growth snapshots rather than directly observed evolutionary time points of E. coli; the ordering represents relative core membership or hypothesized age only.

Directly taking the induced subgraphs of these node prefixes produced networks substantially denser than those assumed by the autoregressive growth setting. We therefore constructed sparse snapshots using a temporal-top-$m$ procedure. For each new node in the pseudo-temporal ordering, only its edges to earlier nodes in the complete preprocessed network were considered, with priority given to edges supported by a larger number of shared reactions. Remaining ties were resolved using, in order, the degree of the earlier node in the complete network, its pseudo-temporal position, and its metabolite identifier. We retained at most $m=2$ or $m=3$ edges from each new node to earlier nodes, producing the temporal-top-k m=2 and temporal-top-k m=3 datasets, respectively. Edge weights were used only to determine the retention order and were discarded after sparsification; all subsequent experiments used undirected, unweighted simple graphs. The implementation allowed disconnected snapshots to be repaired by adding inter-component edges from the original induced subgraph, but this operation was not triggered for any of the m2 or m3 snapshots used in the experiments.

\section{Supplementary Note 4: Generalizability and a Unified View of Function-Structure-Growth Relationships}

Real-world network datasets are often heterogeneous, with different systems potentially shaped by distinct dominant generative mechanisms. To test whether our framework can operate in this setting, we trained a single model on a mixed dataset containing networks with varying degrees of modularity, degree heterogeneity, and small-world organization. The goal was to assess whether the model, guided solely by the partition function, could generalize across different network archetypes and, more importantly, to uncover a unified relationship between a network's function, its structure, and its underlying growth mechanism.

\begin{figure}[!htbp]
\centering
\includegraphics[width=1\linewidth]{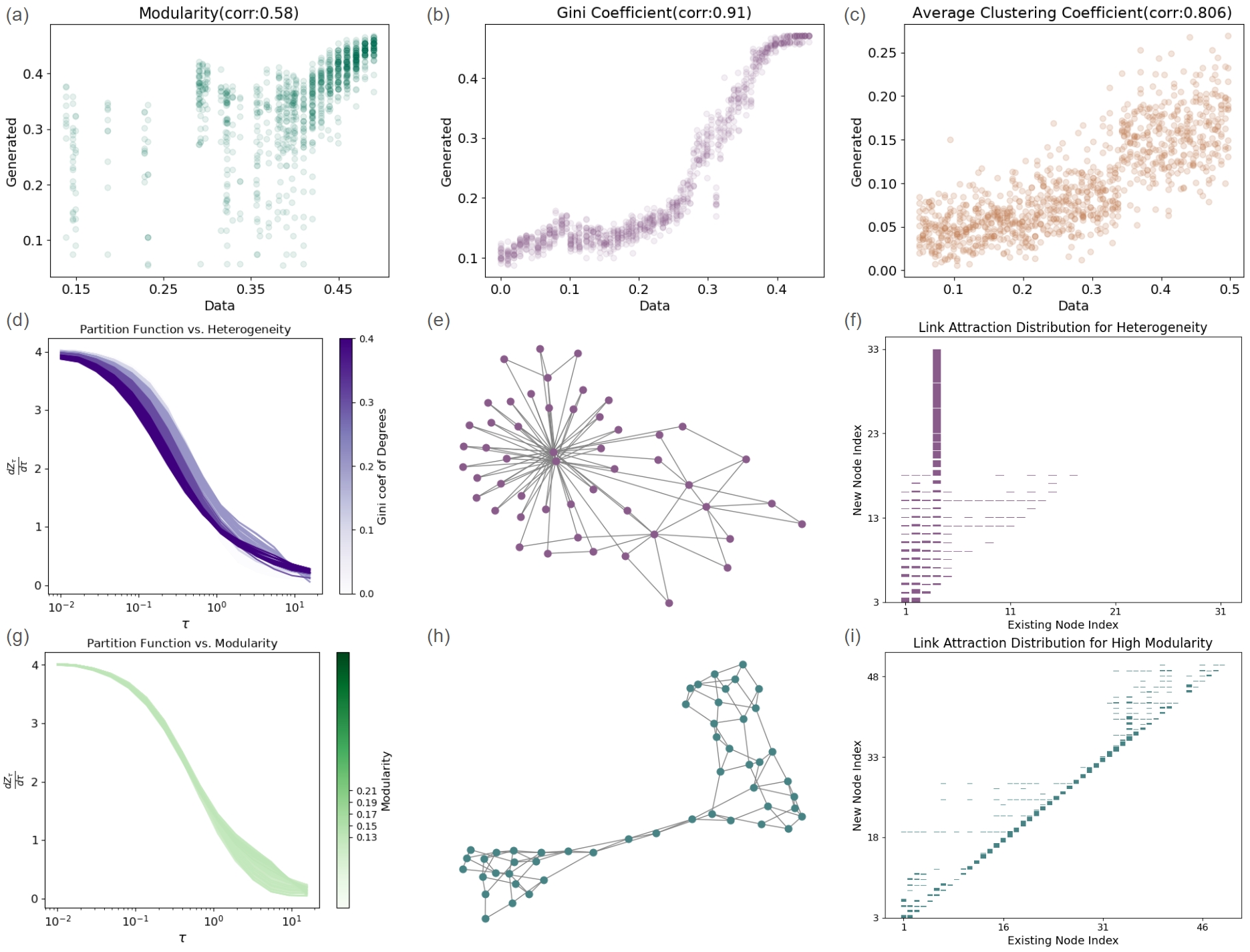}
\caption{\label{fig:foundation}\small{\textbf{Model Trained on Mixed Datasets:} Subplot a-c: Correlation coefficients between modularity, degree distribution Gini coefficient, and average clustering coefficient of generated and existing networks; Subplot d: Changes in the negative derivative of partition functions for networks with different heterogeneity levels (measured by degree distribution Gini coefficient) in the dataset; Subplot e: Network structure with strong heterogeneity generated by the model; Subplot f: Probability distribution of edge connections to existing nodes when new nodes join, for generating the network structure shown in subplot e; Subplot g: Changes in the negative derivative of partition functions for networks with different community structure strengths (measured by modularity) in the dataset; Subplot h: Network data with strong community structure generated by the model; Subplot i: Probability distribution of edge connections to existing nodes when new nodes join, for generating the network structure shown in subplot h.}}
\end{figure}

Our results demonstrate broad generalizability. After training on the mixed dataset, the model was able to reliably generate networks that structurally matched the original data points. As shown in Fig. \ref{fig:foundation}a-c, key structural metrics of the generated networks—including modularity ($r=0.58$), degree heterogeneity as measured by the Gini coefficient ($r=0.91$), and the average clustering coefficient ($r=0.806$)—exhibit strong positive correlations with those of their corresponding target networks. This confirms that the partition function serves as a sufficiently rich dynamical descriptor to guide the generation of a wide variety of network topologies, even when the model is trained on a diverse and complex dataset.

More profoundly, this generalized setup allows us to decipher the direct link between the shape of the partition function and the emergent growth rules. First, we find that networks with high heterogeneity, characterized by dominant hubs (Fig. \ref{fig:foundation}e), consistently map to a partition function that decays slowly for small $\tau$ and then drops sharply for large $\tau$ (Fig. \ref{fig:foundation}d). A slow initial decay signifies that the presence of hubs impedes rapid local diffusion, while the subsequent sharp drop indicates efficient global diffusion facilitated by these same hubs acting as long-range bridges [\href{Manuscript.pdf\#cite.Ghavasieh2020SFT}{24}, \href{Manuscript.pdf\#cite.Ghavasieh2023generalized}{48}]. The growth mechanism learned by our model for such a partition-function profile is one of monopolistic attachment: a few "old" nodes (those introduced early in the growth process) almost exclusively capture all connections from new nodes (Fig. \ref{fig:foundation}f). Second, networks with strong community structure, or high modularity (Fig. \ref{fig:foundation}h), are associated with a partition function that exhibits a pronounced flattening at large $\tau$ values (Fig. \ref{fig:foundation}g). This plateau signifies that global information diffusion is severely hindered, as information becomes "trapped" within densely connected modules [\href{Manuscript.pdf\#cite.Ghavasieh2020SFT}{24}, \href{Manuscript.pdf\#cite.Ghavasieh2023generalized}{48}]. The generative rule discovered for this partition-function profile is one of associative attachment: new nodes preferentially connect to other recently added nodes, effectively forming cohesive clusters and separating themselves from older parts of the network (Fig. \ref{fig:foundation}i).

These findings provide a unified, first-principles-based understanding, directly linking the partition-function profile as a global dynamical descriptor of a network to the specific local growth rules that give rise to its structure. It is worth noting that while our model finds a plausible generative solution for a given partition-function profile, this inverse problem is likely degenerate; other, potentially distinct, growth mechanisms or final topologies may also exist that yield a similar partition function.

\section{Supplementary Note 5: Function-Matched Data Augmentation for Network Dismantling}

\subsection{Experimental design}

We evaluated whether function-matched synthetic networks can improve the transfer of graph-learning-based dismantling algorithms from small training graphs to large real-world networks. Four real networks—a crime co-offending network, the European road network, a power-grid network and the Cogentco telecommunications network—were used as downstream targets [\href{Manuscript.pdf\#cite.decker1991stlouis}{36}, \href{Manuscript.pdf\#cite.subelj2011robust}{37}, \href{Manuscript.pdf\#cite.Watts1998}{8}, \href{Manuscript.pdf\#cite.knight2011topology}{38}]. For each target, we constructed a target-specific training dataset composed of small graphs whose Laplacian-spectral behaviour approximated that of the target network. NIRM~[\href{Manuscript.pdf\#cite.zhang2022dismantling}{34}] was evaluated on Crime and Cogentco, and FINDER~[\href{Manuscript.pdf\#cite.fan2020finding}{35}] on Euroroad and Power. For each target, the corresponding model was trained on the function-matched dataset and evaluated on the real network. As a baseline, the same model architecture and training protocol were applied to a dataset generated from conventional synthetic-network models. This design isolates the effect of the training-graph distribution while keeping the downstream learning algorithm unchanged.

\subsection{Generation of function-matched datasets}

For each target network, we first constructed the combinatorial Laplacian $L=D-A$ and evaluated its partition function $Z(\tau)=\mathrm{Tr}[\exp(-\tau L)]$ at 20 logarithmically spaced diffusion scales between $10^{-2}$ and $10^{1}$. A graph generator was then trained to produce 25-node networks with a multiscale spectral profile close to that of the target. The generator started from a two-node seed and added nodes sequentially, with a graph neural network assigning attachment probabilities to the existing nodes. Discrete attachment decisions were sampled using a hard Gumbel–Softmax relaxation with temperature 2 [\href{Manuscript.pdf\#cite.jang2017categorical}{29}, \href{Manuscript.pdf\#cite.maddison2017concrete}{30}]. The spectral objective was defined as the mean absolute discrepancy between the target and generated profiles. The generator was optimized for 5,000 iterations using Adam with a learning rate of $10^{-3}$, after which 4,000 graphs were sampled to form the target-specific training dataset.

\subsection{Conventional synthetic baseline}

The conventional synthetic dataset contained 4,000 small graphs generated in equal proportions from four standard network models: Erdős–Rényi (ER), Watts–Strogatz (WS), Barabási–Albert (BA) and the power-law cluster model [\href{Manuscript.pdf\#cite.erdos1959random}{49}, \href{Manuscript.pdf\#cite.Watts1998}{8}, \href{Manuscript.pdf\#cite.barabasi1999emergence}{9}, \href{Manuscript.pdf\#cite.holme2002growing}{50}]. The ER graphs were generated with connection probability $p=0.1$; the WS graphs used neighbourhood size $k=4$ and rewiring probability $p=0.1$; the BA graphs used $m=3$ edges for each incoming node; and the power-law cluster graphs used $m=3$ and triangle-formation probability $p=0.05$. Each model contributed 1,000 graphs. Initial graph sizes were sampled between 20 and 26 nodes, and isolated nodes and self-loops were removed before feature and label construction. These graphs provided a structurally diverse but target-independent baseline for evaluating the benefit of function-matched training data.

\subsection{LCC curves and AUC evaluation}

At test time, each trained dismantling model was applied to the corresponding real-world target network to determine a node-removal sequence. For NIRM, node-importance scores were computed once on the intact network, and nodes were subsequently removed in descending order of their predicted scores without recalculating the ranking. FINDER instead constructed the removal sequence through its learned sequential decision policy [\href{Manuscript.pdf\#cite.fan2020finding}{35}], selecting the next node according to the current dismantling state. After each node removal, performance was quantified by the relative size of the largest connected component,

\begin{equation}
R(q)=\frac{|\mathrm{LCC}(G_q)|}{N_0},
\end{equation}

where $G_q$ denotes the residual network after removing a fraction $q$ of the nodes and $N_0$ is the number of nodes in the original network. Overall dismantling performance was summarized by the area under the $R(q)$ curve, calculated using trapezoidal integration [\href{Manuscript.pdf\#cite.schneider2011mitigation}{18}, \href{Manuscript.pdf\#cite.braunstein2016network}{51}]. A smaller AUC indicates that the network is fragmented after removing fewer nodes and therefore corresponds to better dismantling performance. LCC curves and AUC values were aggregated across repeated training runs and reported as the mean and standard deviation.